\documentclass[11pt]{article}

\usepackage[a4paper,margin=2.5cm]{geometry}
\usepackage[T1]{fontenc}
\usepackage[utf8]{inputenc}
\usepackage{lmodern}
\usepackage{amsmath}
\usepackage{graphicx}
\usepackage{booktabs}
\usepackage{multirow}
\usepackage{xcolor}
\usepackage{microtype}
\usepackage{tikz}
\usetikzlibrary{positioning,arrows.meta}
\usepackage{titlesec}
\usepackage{caption}
\usepackage[round,authoryear]{natbib}
\usepackage{hyperref}
\usepackage{adjustbox}
\usepackage{subcaption}
\usepackage{tabularx}

\usepackage{listings}
\usepackage{fancyvrb}
\definecolor{codebg}{RGB}{248,248,248}
\definecolor{codeframe}{RGB}{190,190,190}
\definecolor{codegray}{RGB}{120,120,120}
\hypersetup{
  colorlinks=true,
  linkcolor=blue!55!black,
  citecolor=blue!55!black,
  urlcolor=blue!55!black,
  pdftitle={SwitchXL-Think - Pick Any Language of Thought: A Cold-Start Recipe for Switchable Reasoning Languages in LLMs},
  pdfauthor={Luis Vasquez-Reina}
}

\definecolor{headingcolor}{RGB}{20,60,110}
\titleformat{\section}{\Large\bfseries\color{headingcolor}}{\thesection}{0.8em}{}
\titleformat{\subsection}{\large\bfseries\color{headingcolor}}{\thesubsection}{0.7em}{}
\titleformat{\subsubsection}{\normalsize\bfseries\color{headingcolor}}{\thesubsubsection}{0.6em}{}
\titlespacing*{\section}{0pt}{1.6ex plus .4ex}{0.9ex}
\titlespacing*{\subsection}{0pt}{1.3ex plus .3ex}{0.7ex}

\graphicspath{{images/}{plots/}}

\newcommand{\thinklang}[1]{\texttt{<#1>}}
\newcommand{\smollm}{SmolLM3-3B}
\newcommand{\openthinker}{OpenThinker3-7B}

\newcommand{\switchOpenthinker}{\projectname{}-\openthinker{}}
\newcommand{\switchSmollm}{\projectname{}-\smollm{}}

\newcommand{\projectname}{\texttt{SwitchXL-Think}}
\newcommand{\datasetname}{\projectname{} Dataset}

\definecolor{langA}{RGB}{198,222,241}
\definecolor{langB}{RGB}{255,240,195}
\definecolor{langC}{RGB}{205,230,199}

\definecolor{userblue}{RGB}{220,237,250}
\definecolor{apipurple}{RGB}{237,226,250}
\definecolor{llmgreen}{RGB}{222,240,222}
\definecolor{darkblue}{RGB}{55,91,125}
\definecolor{darkpurple}{RGB}{112,83,145}
\definecolor{darkgreen}{RGB}{65,120,85}

\title{\projectname{} - Pick Any Language of Thought: A Cold-Start Recipe for Switchable Reasoning Languages in LLMs}

\author{Luis Vasquez-Reina \\
  Barcelona Supercomputing Center (BSC) \\
  \texttt{luis.vasquez@bsc.es} \\}

\begin{document}
\date{}
\maketitle

\begin{abstract}
Chain-of-thought (CoT) reasoning in large language models is overwhelmingly
produced in English, regardless of the user's language, leaving non-English speakers unable to follow or audit the model's thinking.
We present, to the best of our knowledge, the first recipe that yields a cold-start model in which the reasoning language is a per-request controllable parameter at inference time. We show that very little is needed: we sample ~4{,}000 unique prompts from the parallel ReasonXL corpus (5 languages), expand them into all 25 combinations of five prompt ${\times}$ five reasoning languages (${\sim}$100 K examples), and fine-tune \smollm{} and \openthinker{}. At inference time, a modified chat template selects the reasoning language by appending a language tag inside the thinking block. 
On WildChat prompts machine-translated into eight languages, including three (Catalan, Basque, Russian) unseen during training, the requested and detected reasoning languages coincide for trained languages, the final answer follows the user's prompt language largely independently of the reasoning language, while behavior in the unseen languages is erratic. Following current literature, we
position this SFT as a format-instilling cold-start whose task-accuracy cost should be recoverable with multilingual RL.
\end{abstract}
\begin{figure}[!ht]
\centering

\begin{adjustbox}{max width=0.98\textwidth, center}
\begin{tikzpicture}[
    font=\small,
    >=stealth,
    user/.style={
        draw=darkblue,
        fill=userblue,
        rounded corners=8pt,
        line width=0.9pt,
        minimum width=4cm,
        minimum height=2cm,
        align=center
    },
    api/.style={
        draw=darkpurple,
        fill=apipurple,
        rounded corners=7pt,
        line width=0.9pt,
        inner sep=10pt
    },
    llm/.style={
        draw=darkgreen,
        fill=llmgreen,
        rounded corners=10pt,
        line width=1pt,
        minimum width=3.2cm,
        minimum height=2cm,
        align=center
    },
    output/.style={
        draw=darkgreen,
        fill=llmgreen!35,
        rounded corners=8pt,
        line width=0.9pt,
        dashed,
        text width=5.2cm,
        inner sep=9pt,
        align=left,
        font=\scriptsize
    },
    title/.style={
        font=\bfseries\small
    }
]

% ------------------------------------------------
% USER
% ------------------------------------------------

\node[user] (user) at (0,-1.2) {};

% User message
\node[align=center, font=\small]
      at (0,-1.2)
      {Explain how attention\\
       mechanisms work.};

% Speech bubble tail
\draw[darkblue, fill=userblue, line width=0.9pt]
    (-0.85,-2.05) -- (-1.05,-2.35) -- (-0.45,-2.05);

\node[title, text=darkblue] at (0,0.0) {USER};

% ------------------------------------------------
% API REQUEST CARD
% ------------------------------------------------

\node[api] (request) at (6.1,1.25) {
    \begin{tabular}{@{}l@{}}
        \textbf{\textcolor{darkpurple}{HTTP POST Request body:}} \\[4pt]
        \texttt{\quad "model": "model-name",} \\[2pt]
        \texttt{\quad "messages": [...],} \\[2pt]
        \texttt{\quad ...,} \\[2pt]
        \texttt{\quad "chat\_template\_kwargs": \{} \\[2pt]
        \texttt{\quad \hspace{5pt} "think\_lang": "<spanish>",} \\[2pt]
        \texttt{\quad \hspace{5pt} \}} \\[2pt]
        \texttt{\}}
    \end{tabular}
};

\node[title, text=darkpurple] at (6.1,4.0)
    {API REQUEST};

% ------------------------------------------------
% INFERENCE ARROW
% ------------------------------------------------

\draw[->, line width=1.5pt, darkpurple]
    (2.0,-1.2) -- (10.5,-1.2)
    node[midway, below=5pt, font=\bfseries]
    {Inference request};

% ------------------------------------------------
% LANGUAGE MODEL
% ------------------------------------------------

\node[llm] (model) at (12.1,-1.2) {};

%\node[title] (dd) at (12.1,-30.0) {Hei};

\node[title, text=darkgreen] at (12.1,0.0)
    {LLM};
\node[] at (12.1,-2.0)
    {New chat template};

% Neural network nodes
\foreach \x/\y in {
    11.35/-0.85,
    11.35/-1.2,
    11.35/-1.55,
    11.85/-0.7,
    11.85/-1.2,
    11.85/-1.7,
    12.35/-0.85,
    12.35/-1.55
} {
    \node[circle, fill=white, draw=darkgreen,
          minimum size=5pt, inner sep=0pt]
          at (\x,\y) {};
}

% Neural network connections
\foreach \a in {-0.85,-1.2,-1.55} {
    \foreach \b in {-0.7,-1.2,-1.7} {
        \draw[darkgreen!60, thin]
            (11.35,\a) -- (11.85,\b);
    }
}

\foreach \a in {-0.7,-1.2,-1.7} {
    \foreach \b in {-0.85,-1.55} {
        \draw[darkgreen!60, thin]
            (11.85,\a) -- (12.35,\b);
    }
}

% ------------------------------------------------
% MODEL OUTPUT: REASONING TRACE AND ANSWER
% ------------------------------------------------

\node[output] (output) at (17.0,-1.2) {

    \textbf{\textcolor{darkgreen}{Reasoning trace:}}\\[4pt]

    Para explicar cómo funcionan los mecanismos
    de atención, primero debo describir qué es
    la atención, luego cómo se calcula y
    finalmente su importancia en los modelos.

    \vspace{3pt}
    %\noindent\textcolor{darkgreen!60}{\rule{\linewidth}{0.5pt}}
    %\vspace{4pt}

    \textbf{\textcolor{darkgreen}{Answer:}}\\[4pt]

    Attention is a mechanism that allows an LLM to ....
};

% ------------------------------------------------
% CONNECTIONS BETWEEN LLM AND OUTPUT
% ------------------------------------------------

% Upper connection
\draw[dashed, darkgreen, line width=0.9pt]
    (model.north east) -- (output.north west);

% Lower connection
\draw[dashed, darkgreen, line width=0.9pt]
    (model.south east) -- (output.south west);

% ------------------------------------------------
% DECORATIVE DETAILS
% ------------------------------------------------

%\node[text=darkpurple, font=\large]
%    at (4.1,-0.75) {$\star$};

%\node[text=darkgreen, font=\large]
%    at (9.5,-1.65) {$\star$};

\end{tikzpicture}
\end{adjustbox}

\caption{
After our fine-tuning, a modified chat template is used for inference. The language of reasoning can be chosen by the \texttt{think\_lang} parameter in the model's modified chat template.
}

\label{fig:inference_request}
\end{figure}
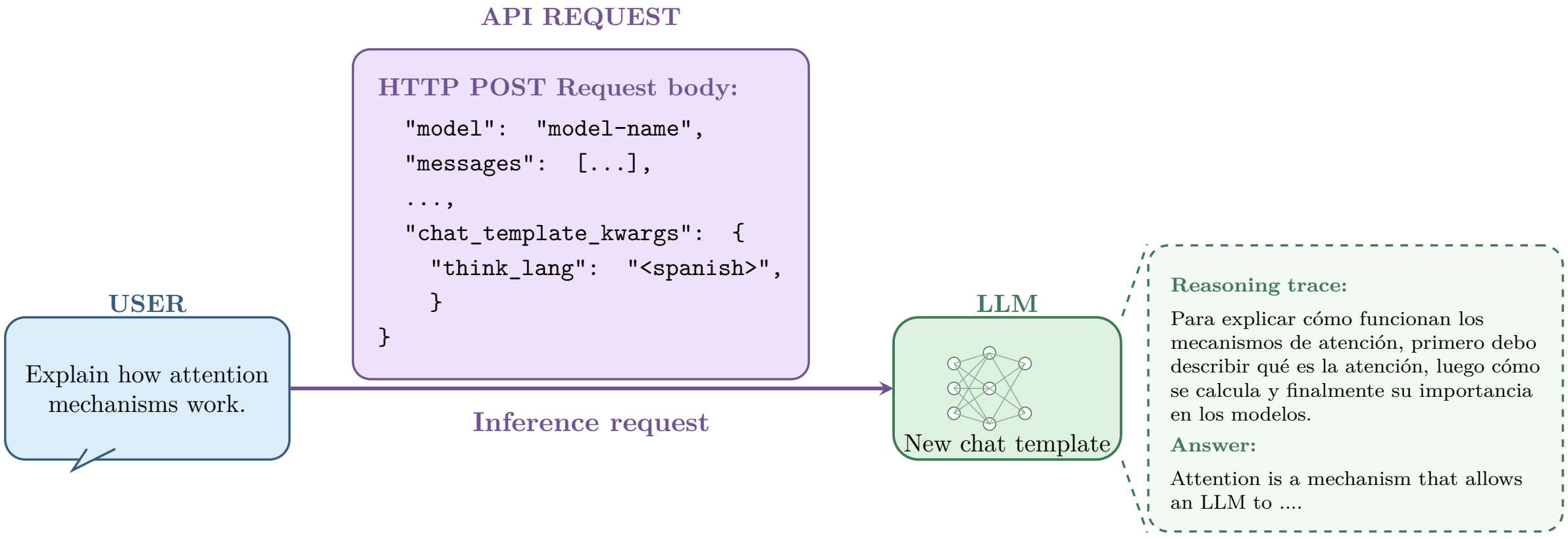

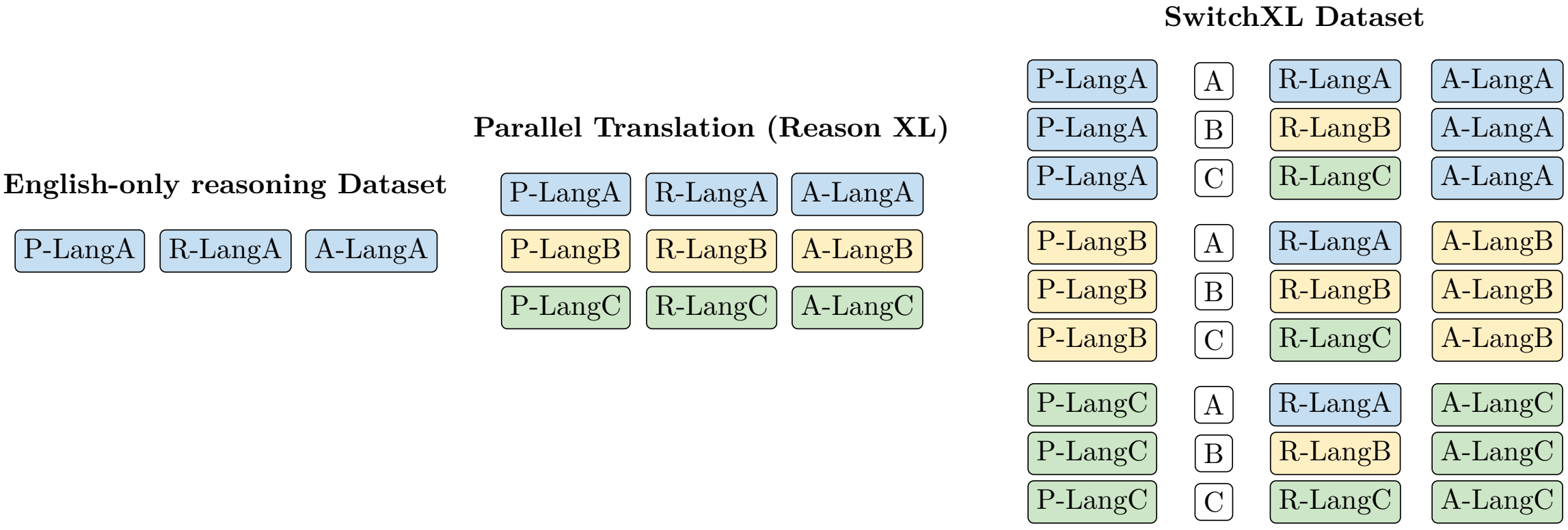
\begin{figure}[!ht]
\centering

\resizebox{0.95\textwidth}{!}{%
\begin{tikzpicture}[
    box/.style={
        draw=black,
        rounded corners=2pt,
        minimum width=1.3cm,
        minimum height=0.35cm,
        inner sep=3pt,
        font=\small,
        align=center
    },
    A/.style={box, fill=langA},
    B/.style={box, fill=langB},
    C/.style={box, fill=langC},
    letter/.style={
        box,
        fill=white,
        minimum width=0.4cm
    }
]

% ==========================================
% LEFT SECTION
% ==========================================

\node[A] at (0,0) {P-LangA};
\node[A] at (1.8,0) {R-LangA};
\node[A] at (3.6,0) {A-LangA};

% ==========================================
% MIDDLE SECTION
% ==========================================

% Column 1
\node[A] at (6.0,0.7) {P-LangA};
\node[B] at (6.0,0)   {P-LangB};
\node[C] at (6.0,-0.7){P-LangC};

% Column 2
\node[A] at (7.8,0.7) {R-LangA};
\node[B] at (7.8,0)   {R-LangB};
\node[C] at (7.8,-0.7){R-LangC};

% Column 3
\node[A] at (9.6,0.7) {A-LangA};
\node[B] at (9.6,0)   {A-LangB};
\node[C] at (9.6,-0.7){A-LangC};

% ==========================================
% RIGHT SECTION
% ==========================================

% ----- Group A -----

\node[A] at (12.5,2.1) {P-LangA};
\node[letter] at (14.0,2.1) {A};
\node[A] at (15.5,2.1) {R-LangA};
\node[A] at (17.5,2.1) {A-LangA};

\node[A] at (12.5,1.5) {P-LangA};
\node[letter] at (14.0,1.5) {B};
\node[B] at (15.5,1.5) {R-LangB};
\node[A] at (17.5,1.5) {A-LangA};

\node[A] at (12.5,0.9) {P-LangA};
\node[letter] at (14.0,0.9) {C};
\node[C] at (15.5,0.9) {R-LangC};
\node[A] at (17.5,0.9) {A-LangA};

% ----- Group B -----

\node[B] at (12.5,0.1) {P-LangB};
\node[letter] at (14.0,0.1) {A};
\node[A] at (15.5,0.1) {R-LangA};
\node[B] at (17.5,0.1) {A-LangB};

\node[B] at (12.5,-0.5) {P-LangB};
\node[letter] at (14.0,-0.5) {B};
\node[B] at (15.5,-0.5) {R-LangB};
\node[B] at (17.5,-0.5) {A-LangB};

\node[B] at (12.5,-1.1) {P-LangB};
\node[letter] at (14.0,-1.1) {C};
\node[C] at (15.5,-1.1) {R-LangC};
\node[B] at (17.5,-1.1) {A-LangB};

% ----- Group C -----

\node[C] at (12.5,-1.9) {P-LangC};
\node[letter] at (14.0,-1.9) {A};
\node[A] at (15.5,-1.9) {R-LangA};
\node[C] at (17.5,-1.9) {A-LangC};

\node[C] at (12.5,-2.5) {P-LangC};
\node[letter] at (14.0,-2.5) {B};
\node[B] at (15.5,-2.5) {R-LangB};
\node[C] at (17.5,-2.5) {A-LangC};

\node[C] at (12.5,-3.1) {P-LangC};
\node[letter] at (14.0,-3.1) {C};
\node[C] at (15.5,-3.1) {R-LangC};
\node[C] at (17.5,-3.1) {A-LangC};

% ==========================================
% SECTION TITLES
% ==========================================

\node[font=\bfseries\small] at (1.8,0.8)
    {English-only reasoning Dataset};

\node[font=\bfseries\small] at (7.8,1.5)
    {Parallel Translation (Reason XL)};

\node[font=\bfseries\small] at (15.0,2.9)
    {SwitchXL Dataset};

\end{tikzpicture}%
}

\caption{Starting with a Parallel Reasoning Dataset in $N$ languages (In \citet{gurgurov2026reasonxl}, $N=5$) from an initial English-only reasoning dataset of size $D$, our recipe consists of varying the languages of the reasoning and adding a corresponding language tag (\texttt{<\{language\}>}), yielding a dataset of size $D\times N \times N$ for SFT, producing a cold-start for a multilingual reasoning model. }
\label{fig:language-combinations}

\end{figure}

\begin{center}
\small
\begin{tabularx}{\textwidth}{X X}
    \toprule
    \textbf{Resource} & \textbf{Link} \\
    \midrule
    Demo          & \href{https://www.youtube.com/watch?v=Xq_4ygKTlvU}{Demonstration Video} \\
    Model             &  \href{https://huggingface.co/BSC-LT/SwitchXL-Think-SmolLM3-3B}{\switchSmollm{}} \\
    Model   & \href{https://huggingface.co/BSC-LT/SwitchXL-Think-OpenThinker3-7B}{\switchOpenthinker{}} \\
    Dataset           & \href{https://huggingface.co/datasets/BSC-LT/SwitchXL-Think-5lang-SFT}{\datasetname{}} \\
    \bottomrule
\end{tabularx}
\end{center}

\section{Introduction}
\label{sec:intro}

While LLMs have improved in multilingual capabilities in recent years, reasoning-capable language models still produce their chain of thought almost exclusively in English \citep{gurgurov2026reasonxl,saji-etal-2026-reasoning}. 
For a user who writes in Spanish, German, or Basque, this means that an
informative part of the model's output, namely the trace of intermediate steps,
dead ends, backtracking and self-corrections, etc., is opaque and unauditable.
Beyond usability, the language used by an LLM may also affect
accuracy \citep{aggarwal2025languagemodelsfactualitydepends}, making control over this a priority of a truly multilingual reasoning system rather than a cosmetic one.

\citet{gurgurov2026reasonxl} recently showed that reasoning can be steered
into a target language with a two-stage pipeline: supervised fine-tuning
(SFT) on a large-scale parallel corpus of reasoning traces (2.5M aligned
samples, 11B tokens per language, in five European languages), followed by reinforcement learning with verifiable rewards (RLVR) to recover task
performance. This pipeline, however, requires substantial resources at both stages. Moreover, the models it produces are tied to producing reasoning in the language of the user prompt: While being able to reason in their five languages, nothing in the resulting model lets a user request, at inference time, that the model reason, say, in German for one conversation and in Italian for the next. To the best of our knowledge, switching the language of reasoning on demand has not previously been available as a \emph{per-request parameter} of a deployed model.

This work focuses on the SFT stage and shows that much less data is needed to cold-start a language-switchable reasoning model. 
We fine-tune the same two models as \citet{gurgurov2026reasonxl} (\smollm{} and \openthinker{}) on a small random sample of their corpus: approximately 4{,}000 unique prompts, each expanded into the full $5\times5$ possibilities of prompt languages and reasoning languages (See Figure \ref{fig:language-combinations}), for roughly 100K training
examples, two orders of magnitude less data than the full corpus. Language control is exposed through a single, minimal mechanism (Figure \ref{fig:inference_request}): a language tag
placed immediately after the opening thinking tag, which is instantiated at generation time via a chat-template argument (\thinklang{spanish}, \thinklang{german}, etc.). Custom system prompts, additional input tokens, or per-language adapters are not necessary. We perform language-control evaluation \S\ref{sec:inference_eval}--\ref{sec:results} on open-ended WildChat prompts translated into eight languages: the five SFT languages plus three \emph{unseen} languages (Catalan, Basque, Russian), crossing all prompt $\times$ requested-reasoning language combinations and scoring language agreement with fastText language identification \citep{fasttext,fasttext2}.

Our contributions are:
\begin{itemize}\itemsep0pt
\item \textbf{A minimal cold-start recipe}
(\S\ref{sec:data}--\ref{sec:training}) for language-switchable reasoning:
a parallel $5{\times}5$ SFT grid over a 4K-problem sample of ReasonXL, a
language-tagged thinking block, and a standard SFT schedule replicating
\citet{gurgurov2026reasonxl}.

\item \textbf{Fine-tuned models} \switchOpenthinker{} and \switchSmollm{} produced from \openthinker{} and \smollm{}. 
\item \textbf{The multilingual-reasoning dataset} produced by our recipe.
\end{itemize}

Our findings are that for languages seen during training, the requested
reasoning language is honored almost always, and the answer language follows
the prompt language regardless of the reasoning language; transfer to unseen languages is minimal. 

After SFT, the reasoning language becomes a \emph{per-request parameter}: at inference time, a single deployed model accepts a language tag that selects the language of the reasoning trace independently of the prompt language, a behavior compatible across serving stacks (vLLM, SGLang, etc.). SFT alone, however, can be expected to cost task performance, which per \citet{chu2025sft} should be recoverable with multilingual RLVR (\S\ref{sec:rl}).

\begin{figure}[ht]
    \centering
    \makebox[\textwidth][c]{%
        \begin{subfigure}{0.44\paperwidth}
            \centering
            \includegraphics[width=\linewidth]{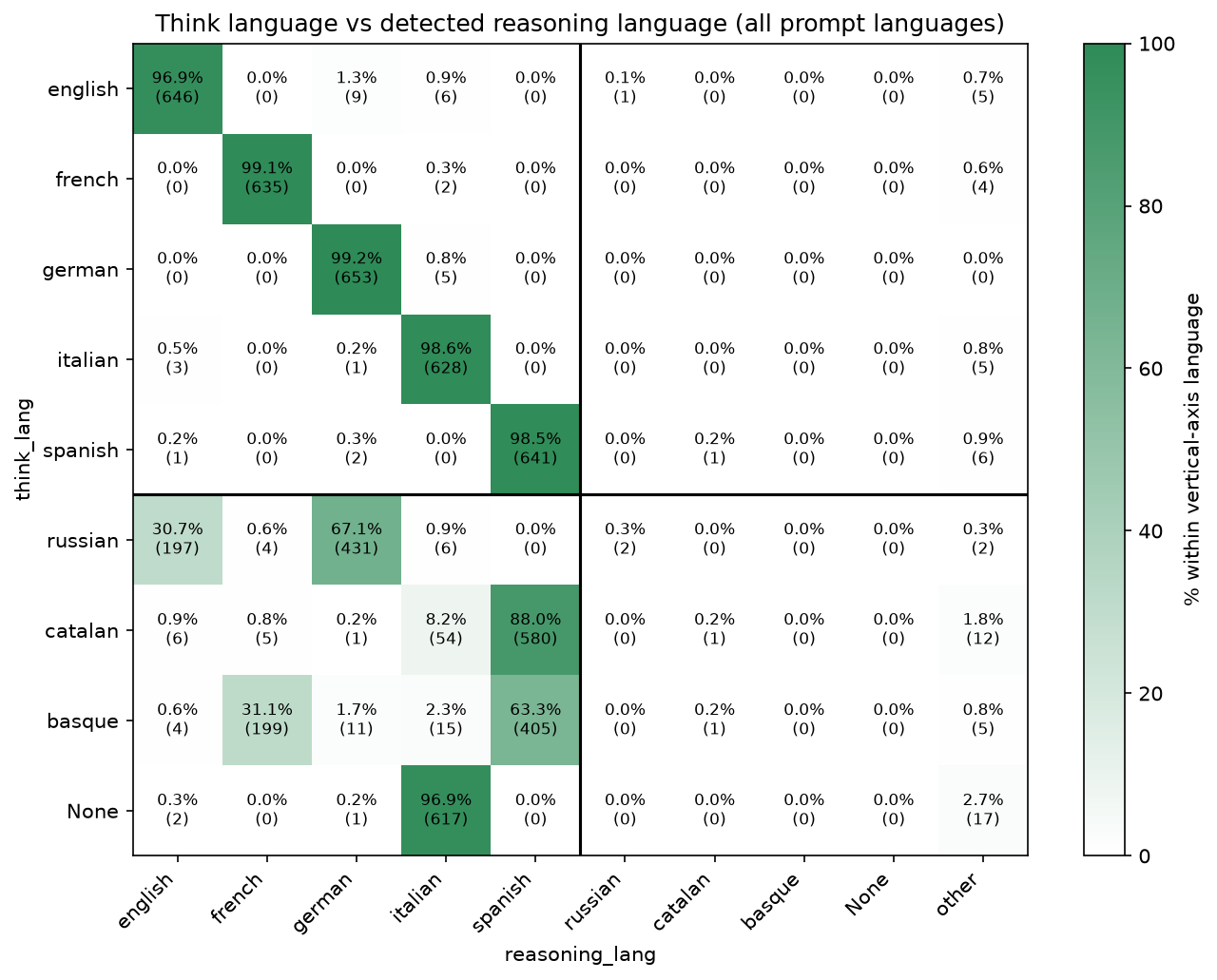}
            \caption{Requested vs.\ detected reasoning language}
            \label{fig:openthinker_reasoning_by_think_all}
        \end{subfigure}
        \hfill
        \begin{subfigure}{0.44\paperwidth}
            \centering
            \includegraphics[width=\linewidth]{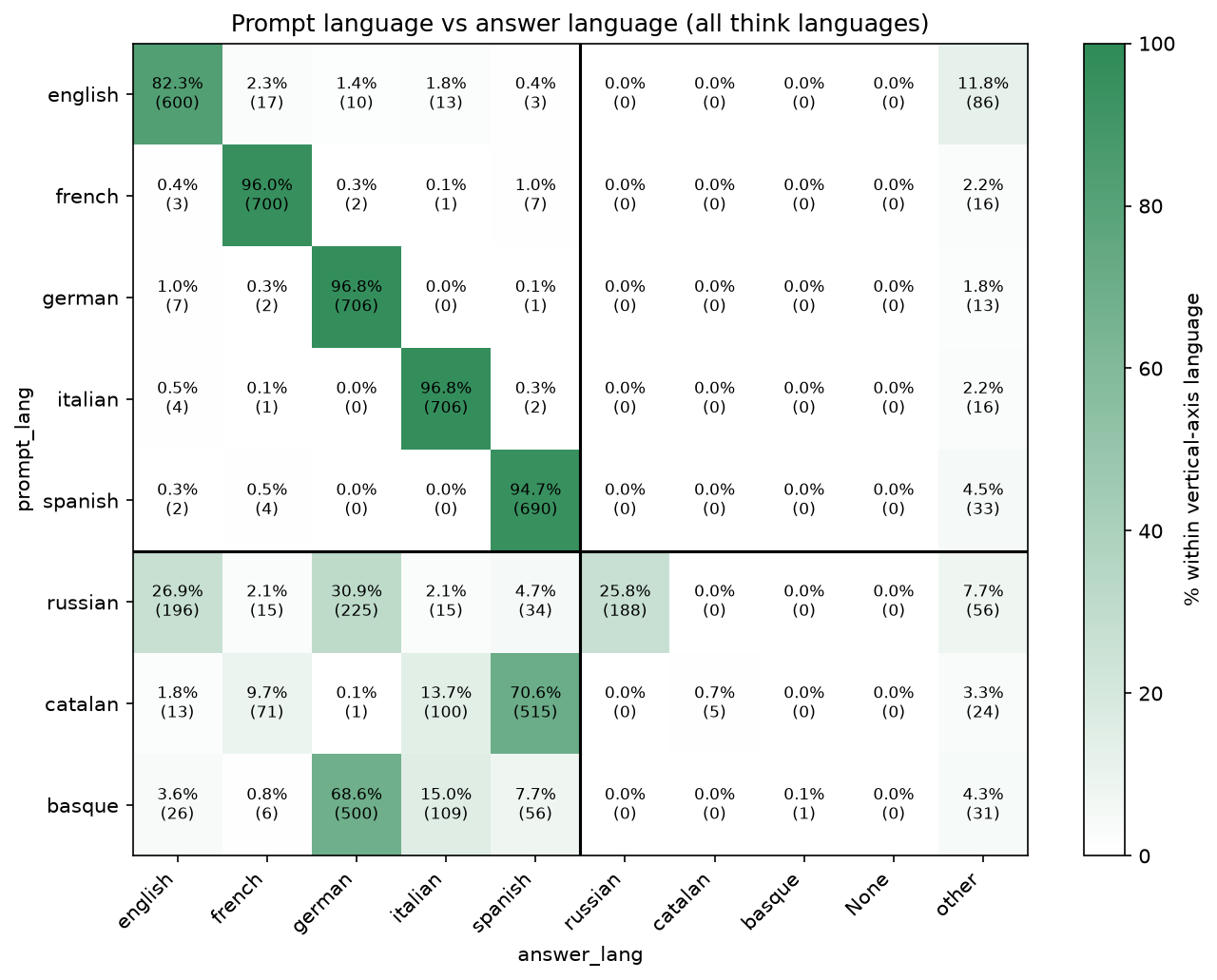}
            \caption{Prompt vs.\ detected answer language}
        \label{fig:openthinker_answer_by_prompt_all}
        \end{subfigure}
    }
   \caption{\openthinker{} after SFT on \datasetname{}:\\ For the languages seen in SFT, the detected language of the reasoning trace largely matches the requested language, independently of the  prompt language. Conversely, the detected language of the model answer matches the language of the user prompt, independently of the requested reasoning language. The behavior for languages not seen in SFT is erratic.}
\end{figure}

\begin{figure}[ht]
    \centering
    \makebox[\textwidth][c]{%
        \begin{subfigure}{0.44\paperwidth}
            \centering
            \includegraphics[width=\linewidth]{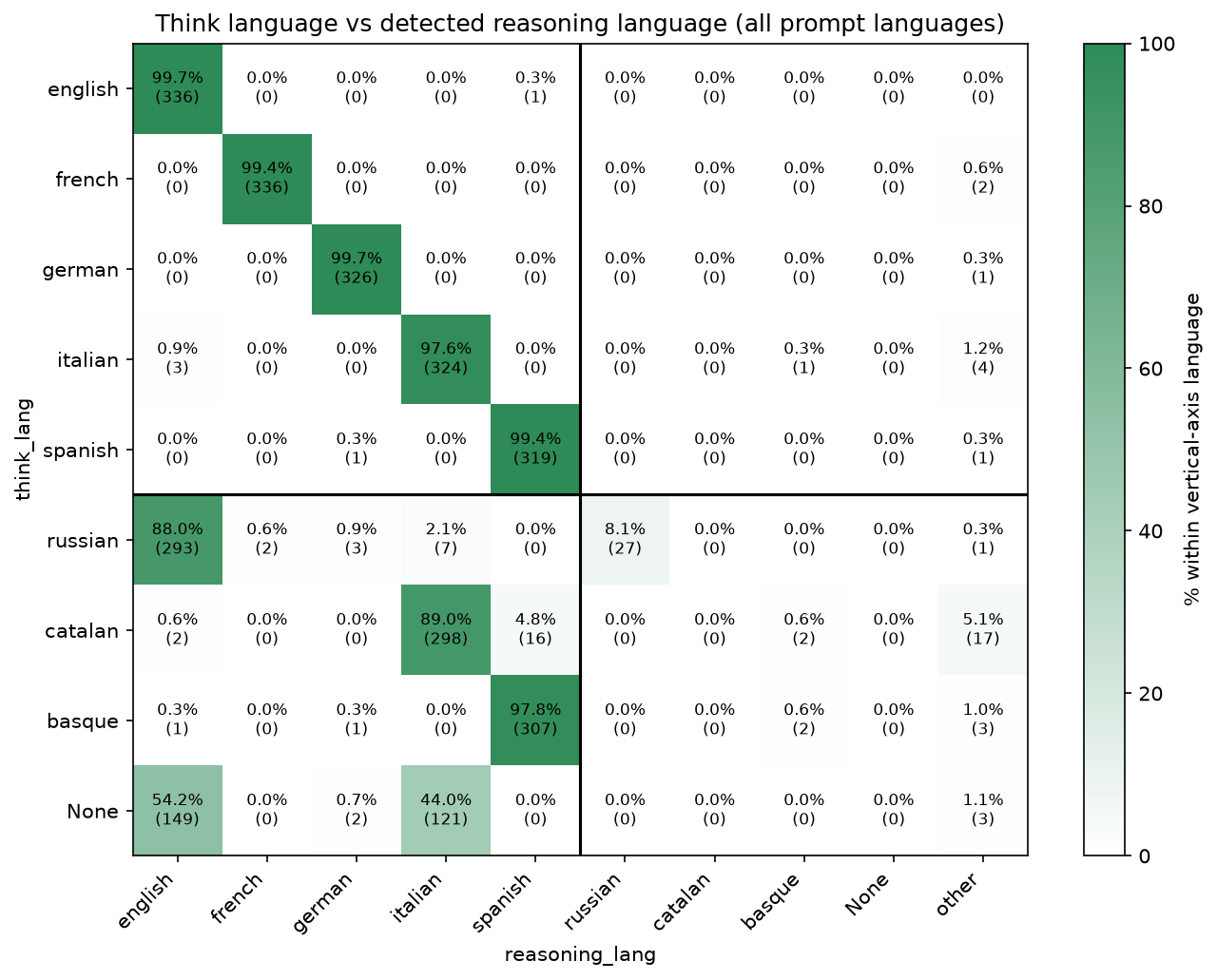}
            \caption{Requested vs.\ detected reasoning language}
            \label{fig:smollm3_reasoning_by_think_all}
        \end{subfigure}
        \hfill
        \begin{subfigure}{0.44\paperwidth}
            \centering
            \includegraphics[width=\linewidth]{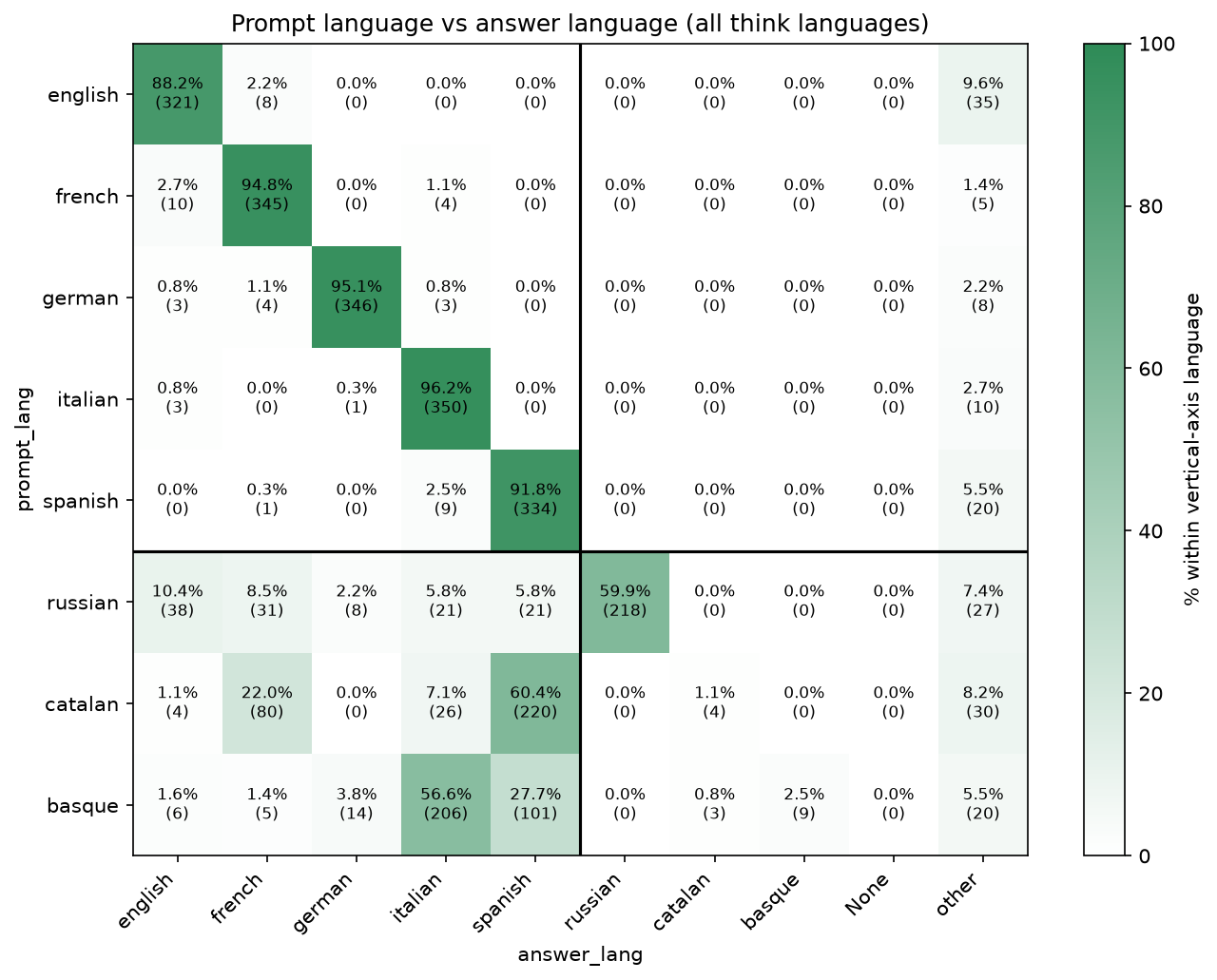}
            \caption{Prompt vs.\ detected answer language}
        \label{fig:smollm3_answer_by_prompt_all}
        \end{subfigure}
    }
   \caption{\smollm{} after SFT on \datasetname{}: Results are similar to \openthinker{}.}
\end{figure}

\section{Related Work}
\label{sec:related}

\paragraph{Reasoning in non-English languages.}
Open reasoning models such as DeepSeek-R1 \citep{deepseekr1}, Qwen3
\citep{qwen3}, \smollm{} \citep{smollm3}, and \openthinker{}
\citep{openthoughts3} reason predominantly in English
regardless of prompt language. \citet{gurgurov2026reasonxl} introduced ReasonXL, the first large-scale parallel corpus of reasoning traces in five European languages, and demonstrated language-specific reasoning via SFT plus RLVR. Their adapted models, however, reason in the language from the user prompt and the reasoning language cannot be switched on command during inference. Our work reuses their corpus and training methodology but studies the \emph{data-efficient cold-start regime} and makes the reasoning language an inference-controllable parameter, adding an explicit per-request control mechanism via the arguments passed to the (modified) chat template.

\paragraph{Language forcing at inference time.}
The term \emph{language forcing} was introduced by
\citet{yong2025crosslingual}, who steer the language of reasoning models at inference time through a combination of prompt-based interventions: a translated filler prefix (e.g., \emph{``Okay, let me try to figure this out.''} in English, \emph{``Bien, d\'ejame intentar resolver esto.''} in Spanish), a system prompt instructing the model to think and answer only in a single target language, and budget forcing via a translated \emph{wait} token. 
They evaluate all four interventions exhaustively on s1 models
(Qwen2.5-based reasoning SFT models), including an $11\times11$
query vs. reasoning-language grid in which the reasoning language is forced into every language independently of the prompt language. They find that there is an inherent \emph{accuracy-compliance trade-off}, as their most language-compliant strategy (a combined approach that enforces near-100\% compliance) is also their least accurate. 

Additionally, \citet{barua2026longchainofthoughtreasoninglanguages}  elicit target-language long CoTs with prefix-based language forcing and find that reasoning in the input language
remains brittle even at 32B parameters ($-28.8\%$ accuracy relative to English reasoning on average), with failures concentrating in output degeneration. However, in all of their settings the reasoning language is bound to either English or the prompt language; none of them exposes the reasoning language as a per-request, prompt-independent control, and none trains the control into the model.

In contrast, we move language control from the prompt into the model itself. During SFT we insert an explicit language tag into the training targets immediately after the opening thinking tag, teaching a single model to (i) reason in a \emph{specific} language independent of the prompt language, (ii) \emph{decouple} the answer language from the requested reasoning language, and (iii) expose the reasoning language as a reliable per-request control via a
\texttt{think\_lang} argument in the (modified) chat template. To our knowledge, we are the first to \emph{train} a reasoning-language control mechanism rather than elicit it by prompting.

\paragraph{SFT vs.\ RL.}
\citet{chu2025sft} showed that SFT tends to memorize and instill output formats, while outcome-based RL generalizes; crucially, SFT remains essential to stabilize the output format that RL subsequently improves. Our cold-start approach follows this framing: SFT enables the model to mimic the \emph{form} (language-tagged reasoning) cheaply, and RL is the natural next step
to recover performance. Nevertheless, truly multilingual RL would be necessary, to avoid ``re-Englishing'' the model's reasoning traces.

\paragraph{Language identification for evaluation.}
We use fastText language identification \citep{fasttext,fasttext2} to
measure whether produced reasoning and answers match the requested and
prompt languages.

\section{A Parallel Language Grid}
\label{sec:data}

\paragraph{Dataset creation}
Our work is based on the ReasonXL dataset \citep{gurgurov2026reasonxl}:
a parallel reasoning dataset in English, French, German, Italian,
Spanish. We sample approximately 4{,}000 unique prompts in English and align them to their translations into the rest of the languages. Every problem is expanded into all
$5\times5 = 25$ combinations of \emph{user-prompt language} and
\emph{reasoning language} (See Figure \ref{fig:language-combinations}). In each example, the user prompt and the
final answer share the same language, while the reasoning trace inside the thinking block varies across languages. This explicitly teaches the model that the answer language tracks the prompt, while the reasoning language is an independent, controllable degree of freedom via the language specific tags inserted right at the beginning of the thinking block (\texttt{<\{lang\}>}, see below for examples). The total training set is
$4{,}000 \times 25 \approx 100{,}000$ examples, of which 1\% are held out
for validation (yielding ${\sim}$99K training and 1K validation examples).
%\clearpage
\paragraph{Thinking block with a language tag}
The single mechanism for language control is a language tag placed immediately after the opening thinking tag. For example:

\begin{Verbatim}[commandchars=\\\{\}]
"<|im_start|>system
You are a helpful assistant
<|im_start|>user
Explain how attention mechanisms work<|im_end|>
<|im_start|>assistant
<think>
\thinklang{spanish}"
\end{Verbatim}

The tag uses the language name (\thinklang{french}, \thinklang{spanish},
\dots). After training, the chat template is modified to accept a new \texttt{think\_lang} argument (See Appendix \ref{app:template}). With this method, no tokens need to be added to the model's vocabulary and the implementation of the switch is straightforward. See Appendix \ref{app:chat_template_examples} for specific examples.

\section{Training}
\label{sec:training}

We fine-tune the two models used by \citet{gurgurov2026reasonxl} for
comparability: \smollm{} \citep{smollm3} and \openthinker{}
\citep{openthoughts3}. Both are trained with full-parameter SFT in bfloat16
using NeMo-RL on BSC's MareNostrum~5, with sequence packing (modified first-fit
decreasing), a maximum sequence length of 16{,}384, a global batch size of
256, and the AdamW optimizer. Following the ReasonXL SFT hyperparameters (their
Table~8), we train for 2 epochs with a peak learning rate of
$8\times10^{-5}$, 10\% linear warmup, and cosine decay to a minimum learning
rate of $8\times10^{-6}$. \smollm{} was trained on 4 nodes and \openthinker{} on 8 nodes. Each node is equipped with 4 NVIDIA Hopper H100 64GB GPUs. Both runs use the same data, seed, and hyperparameters.
Table~\ref{tab:hparams} summarizes the configuration.

\begin{table}[t]
\centering\small
\begin{tabular}{ll}
\toprule
Models & \smollm{}, \openthinker{} \\
Data & \datasetname{} (${\sim}$99K examples) \\
Context length & 16{,}384 \\
Sequence packing & yes \\
Global batch size & 256 \\
Optimizer & AdamW ($\beta_1{=}0.9$, $\beta_2{=}0.999$) \\
Peak LR / min LR & $8\times10^{-5}$ / $8\times10^{-6}$ \\
Schedule & 10\% linear warmup, cosine \\
Epochs & 2 \\
Precision & bfloat16 \\
Grad.\ clipping & 1.0 \\
\bottomrule
\end{tabular}
\caption{SFT configuration, replicating the ReasonXL schedule
\citep{gurgurov2026reasonxl}.}
\label{tab:hparams}
\end{table}

\section{Evaluation}
\label{sec:evaluation}

\subsection{Inference Evaluation}
\label{sec:inference_eval}

\paragraph{Prompts.}
We build an evaluation set of 100 open-ended prompts sampled from WildChat
\citep{wildchat} in English and machine-translate them using GLM-5.3-Flash \citep{glm5team2026glm5vibecodingagentic} into seven further
languages. Five of the languages are SFT languages (English, French, German, Italian, Spanish); three are \emph{unseen} during training (Catalan, Basque, Russian). Unseen languages probe both (i) whether the toggling mechanism for reasoning generalizes beyond the languages paired during training and (ii) the extent to which the model answers in the language of the prompt.

Inference uses vLLM \citep{vllm} OpenAI-compatible servers, and each prompt is answered under all eight \texttt{think\_lang} settings, plus an empty \texttt{think\_lang}\footnote{This recreates the original chat template behavior.}, for $100 \times 8 \times 9 = $ 7{,}200 completions per model (before discarding failed requests and unfinished reasoning traces). Our inference parameters are near-greedy
(temperature $0.01$, top-$p$ $0.95$). 
\paragraph{Metrics.}
On finished completions\footnote{We remove the \thinklang{think\_lang} prefix, special characters, and markdown symbols} we leverage fastText language identification \citep{fasttext,fasttext2}, with a minimum confidence of 70\%:

\begin{itemize}\itemsep0pt
\item \textbf{Reasoning-language match}: the detected language of the
reasoning trace versus the requested \texttt{think\_lang};
\item \textbf{Answer-language match}: the detected language of the answer versus the user-prompt language.
\end{itemize}

\subsection{Model Evaluation}
\label{sec:model_eval}
The ability to select the reasoning language on demand opens a new dimension to the evaluation of reasoning models, as, in principle, performance could differ based on the selected reasoning language \citep{yong2025crosslingual}. Considering this, we focus on evaluating mathematical ability,  through the MGSM benchmark \citep{shi2022language}, in English, Spanish, French, Italian, and German, as in \citet{gurgurov2026reasonxl}.

\begin{figure}[!ht]
    \centering
        \begin{subfigure}{0.6\paperwidth}
            \centering
            \includegraphics[width=\linewidth]{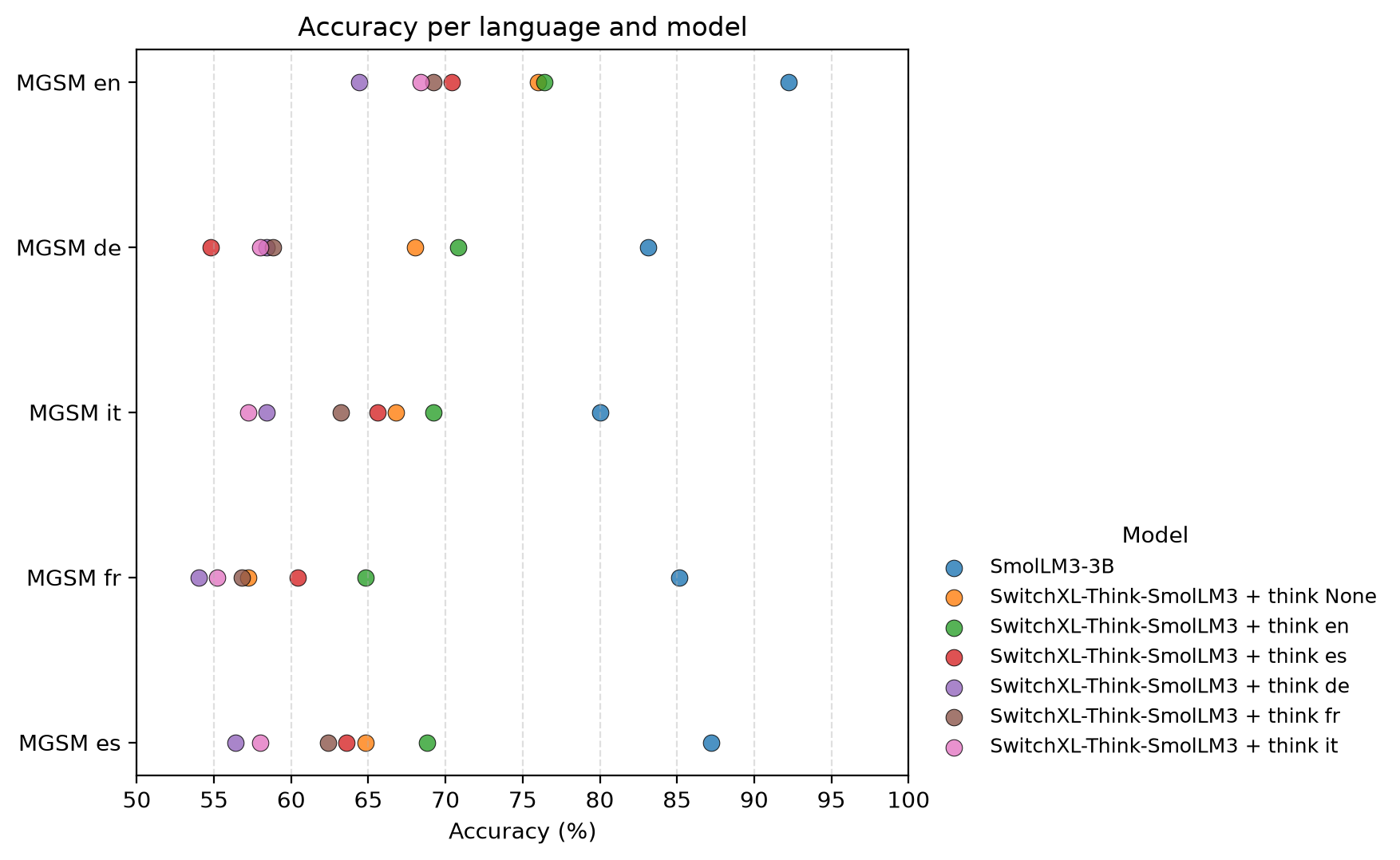}
            \caption{\switchSmollm{} MGSM}
            \label{fig:mgsm_strip_smollm3}
        \end{subfigure}

    \vspace{0.5em}

    \begin{subfigure}{0.8\textwidth}
        \centering
        \includegraphics[width=\linewidth]{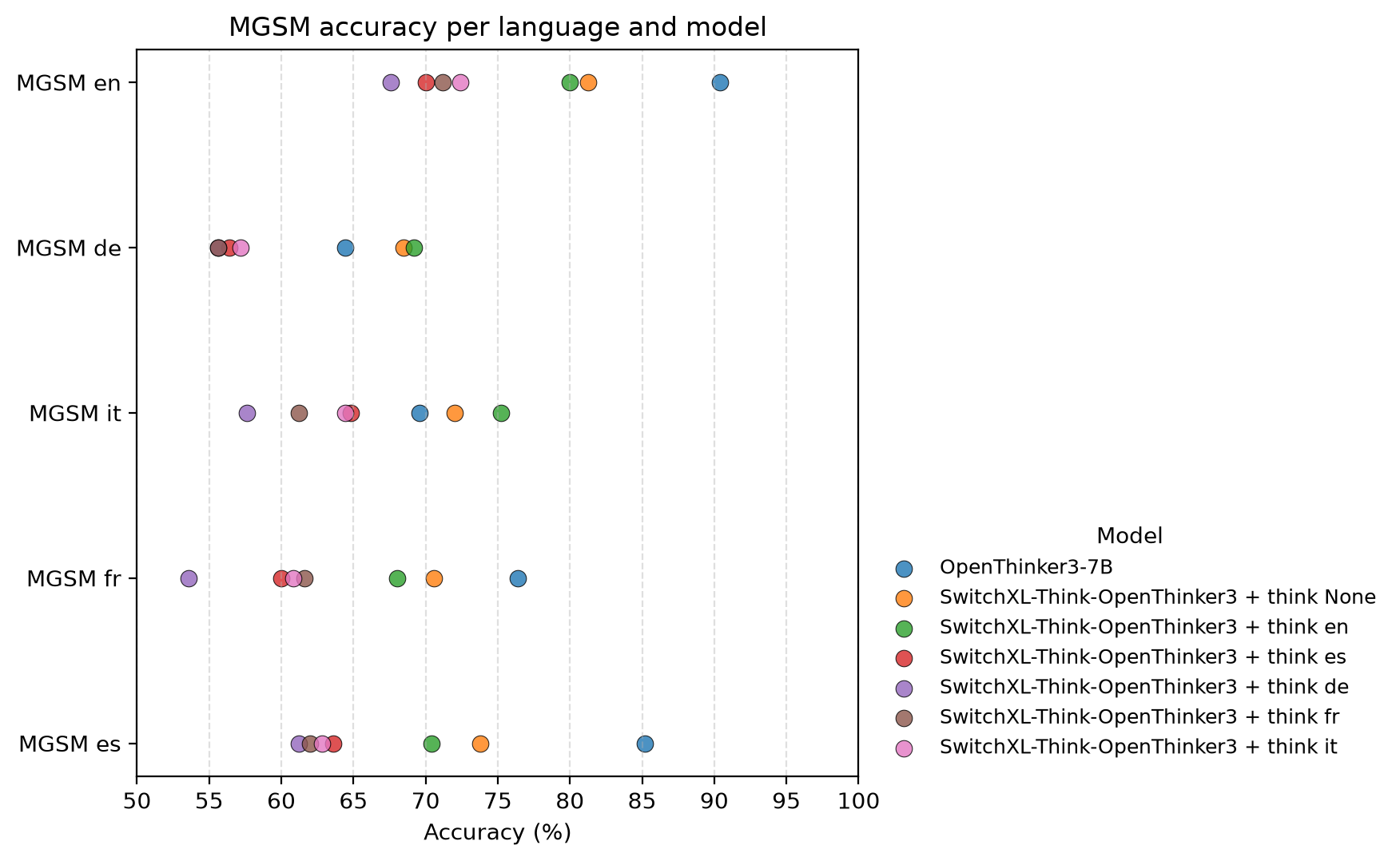}
        \caption{\switchOpenthinker{} MGSM}
        \label{fig:mgsm_strip_openthinker}
    \end{subfigure}

    \caption{MGSM results by requested \texttt{think\_lang}}
    \label{fig:mgsm_by_think_lang}
\end{figure}

\section{Results and Discussion}
\label{sec:results}

\paragraph{Requested vs.\ detected reasoning language.}
For the five languages seen during training, the requested reasoning language is largely honored, both for \switchOpenthinker{}  and \switchSmollm{}. Figures \ref{fig:openthinker_reasoning_by_think_all} and \ref{fig:smollm3_reasoning_by_think_all} show that mass concentrates on the diagonal for seen languages, with agreement above 82\% and 88\%, respectively. This supports the effectiveness of our methodology to train models whose language of reasoning can be controlled at inference time. Crucially, the reasoning traces almost never appear in an unseen language (the right halves of the heatmaps are largely empty). 

For the unseen languages, this agreement disappears, and the reasoning trace tends to collapse to a specific language. Studying the reasons for this collapse poses an interesting research question for future work.
In the case of an empty \texttt{think\_lang}, after manual revision, we noticed an artifact of the SFT: when presented with an open \thinklang{think} tag, the models produced the \thinklang{italian} tag, which triggered reasoning in italian. This blocked the model's ability to use the reasoning format it had before SFT. This behavior is less prevalent for \switchSmollm{} than for \switchOpenthinker{}. We hypothesize that this could be avoided by including data with an empty \texttt{think\_lang} tag during training (that is, including the reasoning format seen during the original training of the model).

\paragraph{Answer language follows the prompt.}
Figure \ref{fig:openthinker_answer_by_prompt_all} and Figure \ref{fig:smollm3_answer_by_prompt_all} cross the prompt language with the detected answer language. For the seen languages, the matrix is diagonal-dominant, and, critically, this agreement holds for every fixed requested reasoning language: the model answers in the user's language regardless of whether the requested reasoning language was seen during SFT.  
This suggests that our methodology decouples the ability to follow the user's language from the ability to reason in a specific language, but now for languages other than English. 

For languages unseen during SFT, the behavior is erratic. Nevertheless, this appears not to be due to our methodology, but an effect of the way the original models were created. \openthinker{} was first trained on an English-heavy reasoning dataset (which even includes a filter of non-English answers, see \citet{openthoughts3}), and \smollm{} was trained to only support English, French, Spanish, German, Italian, and Portuguese \citep{smollm3}. Thus, this behavior can be explained by the prompts being out-of-distribution, rather than by degeneration from our methodology.

\begin{figure}[!ht]
    \centering
    \begin{subfigure}{\textwidth}
        \centering
        \includegraphics[width=0.85\linewidth]{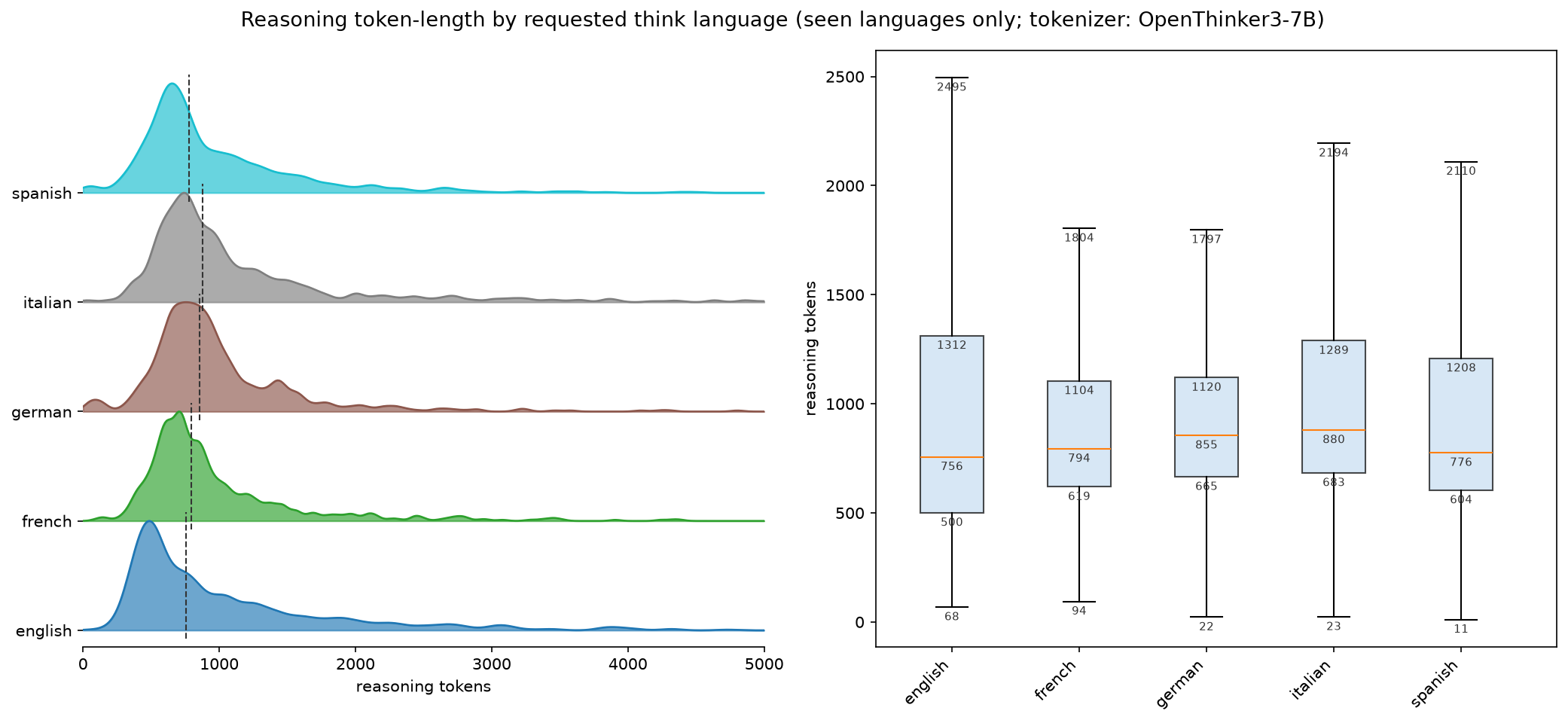}
        \caption{\switchOpenthinker{} Reasoning traces}
        \label{fig:openthinker_reasoning_lengths}
    \end{subfigure}

    \vspace{0.5em}

    \begin{subfigure}{\textwidth}
        \centering
        \includegraphics[width=0.85\linewidth]{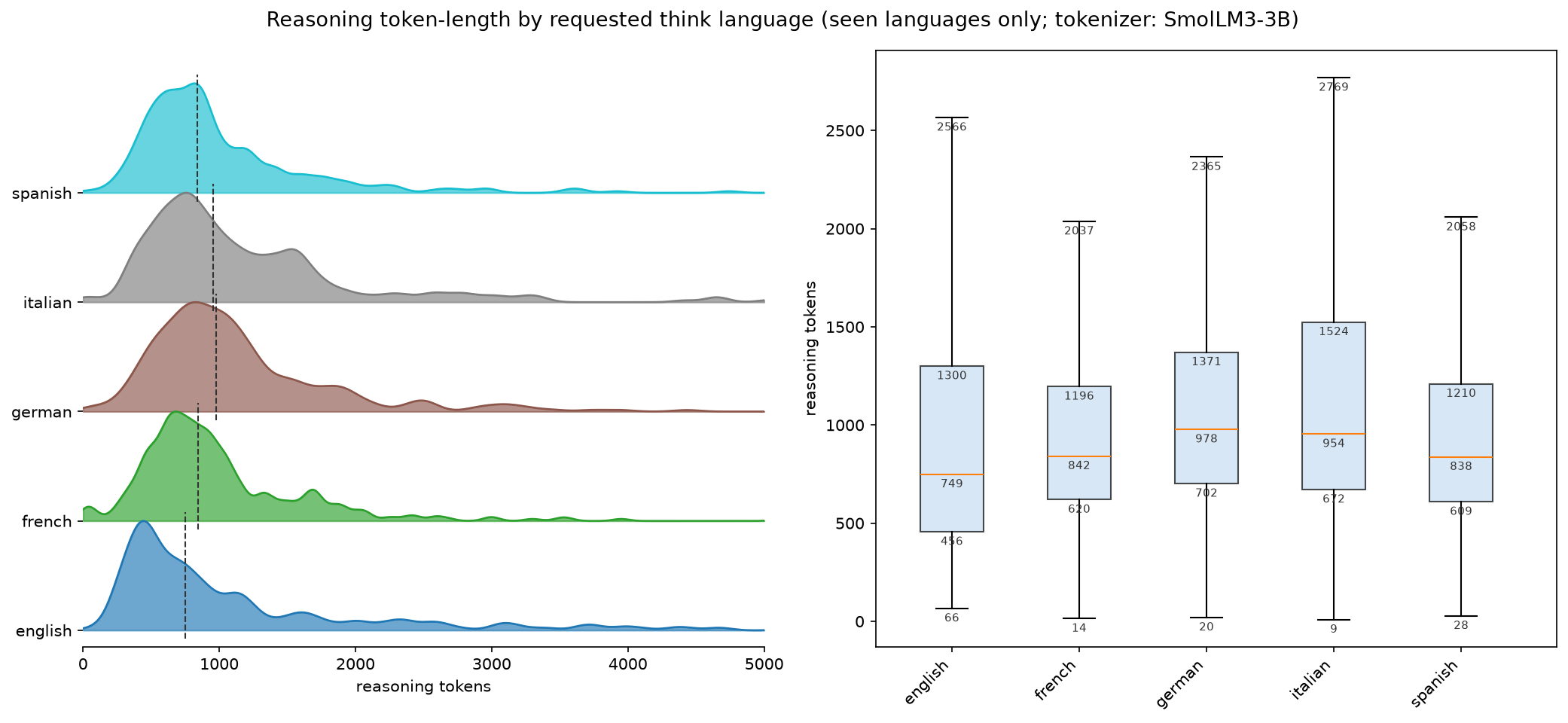}
        \caption{\switchSmollm{} Reasoning traces}
        \label{fig:smollm3_token_lengths}
    \end{subfigure}

    \caption{Token-length distributions of reasoning traces after SFT on \datasetname{} for (a) \switchOpenthinker{} and (b) \switchSmollm{}: distributions keep roughly the shape of the original English data but shift to the right, reflecting the higher fertility for non-English text in most tokenizers.}
    \label{fig:reasoning_traces_lengths}
\end{figure}

\paragraph{Effect of the reasoning language}
Reasoning in a non-English language moderately changes the length of the reasoning trace (Figure \ref{fig:reasoning_traces_lengths}). The distributions of token lengths have roughly the same shape as the original English source, however slightly shifted to the right. This is expected from the well-known fact that most tokenizers tend to be heavily optimized for English text, rather than having a balanced fertility across languages \citep{NEURIPS2023_74bb24dc}. Given the roughly similar shapes of the distributions, we hypothesize that the ``reasoning effort'' required to answer a prompt is independent of the requested reasoning language, and instead, is a function of the difficulty of the prompt's request (no matter the prompt's language).

\paragraph{Lower performance}
Similar to the findings of \citet{gurgurov2026reasonxl}, we obtain lower benchmark performance from both models after SFT. 
Figure \ref{fig:mgsm_by_think_lang} shows a marked drop in performance for \switchSmollm{} and \switchOpenthinker{}, independently of the requested reasoning language. Namely, there is an average drop of 22.9\% for \switchSmollm{} from 85.5\% to 62.6\% (average across reasoning in the seen languages), and 13\% for \switchOpenthinker{} from 77.2\% to 64.1\% (likewise).
It is worth noting that, even after explicit fine-tuning for multilingual reasoning, the best reasoning language continues to be English, which points to the larger presence of English in the data used to create the models.
Complete results are available in Appendix \ref{app:result_tables}.

\section{Future work: Recovering Performance with Multilingual RL}
\label{sec:rl}

These results provide a preliminary validation of the approach, with further optimization left for future work. Our cold-start SFT produces reasoning language control from a very small parallel sample, however, like any narrow SFT, it is generally  expected to cost task performance relative to the base reasoning models. Again, \citet{chu2025sft} showed that SFT is best understood as a format-stabilizing stage on top of which RL generalizes and recovers capability and \citet{gurgurov2026reasonxl} confirmed this in the
multilingual-reasoning setting with RLVR after full-scale SFT. We hypothesize the same holds here, with one important adaptation: the RL stage must itself be \textbf{multilingual}. 
A monolingual (English-only) RL phase would risk optimizing only for the case when the user prompts are in English, possibly neglecting multilingual capabilities. 

Nevertheless, considering the novelty of being able to choose the reasoning language at inference time, we open the research question of whether non-English reasoning could benefit from English-centric RL (e.g. RLVR with English-only prompts, but varying the requested reasoning language).
Concretely, our future plans include running GRPO-style RLVR on multilingual verifiable tasks with verifiers adapted to several languages. We also plan to explore methods for managing the size of the datasets needed for our models, which currently grows quadratically on the number of supported languages.

\section{Limitations}
\label{sec:limitations}
% Our evaluation measures \emph{language control}, not task accuracy: prompts are open-ended, so we report agreement rates rather than benchmark scores, and an accuracy comparison against the base models and against
% \citet{gurgurov2026reasonxl} is required to quantify the cold-start cost that motivates \S\ref{sec:rl}. 
Language identification is an automatic proxy and may misclassify short traces or code-heavy reasoning. Machine-translated prompts may carry translationese. Finally, our study covers five typologically close SFT languages plus three unseen ones; scaling to typologically distant or lower-resource SFT languages remains open.

\section{Conclusion}
We presented a minimal cold-start recipe for a capability that was not previously available: \textit{switching the language of the reasoning trace at inference time}. Specifically, our methodology consists of creating a $N{\times}N$ ($N=5$ languages) parallel mix over a small sample of prompts from ReasonXL, adding a single
language tag inside the thinking block, running standard SFT schedule, and finally modifying the models' chat template. The resulting models follow the requested reasoning language for trained languages, keep the answer in the user's language, while behavior is erratic for unseen languages. We position this as the SFT stage of a
two-stage pipeline whose second, multilingual RLVR stage should recover task performance, a small step towards AI systems that also serve non-English speakers.

\section{Acknowledgments}

This work was carried out at the Barcelona Supercomputing Center-Centro Nacional de Supercomputaci\'on, a national and European reference center for supercomputing and AI research, on MareNostrum~5.\\
Luis Vasquez-Reina acknowledges an AI for science fellowship within the ``Generaci\'on D'' initiative by Red.es, Ministerio para la Transformaci\'on Digital y de la Funci\'on P\'ublica, for talent attraction (C005/24-ED CV1), funded by NextGenerationEU through
PRTR.

% ---------- Explicit References section (natbib would emit an unnumbered one) ----------
\renewcommand{\bibsection}{\section{References}}
\bibliographystyle{plainnat}
\bibliography{references}

\appendix

\section{Chat Template Modifications}
\label{app:template}
After training, the only intervention that enables reasoning-language control
is a modification of the chat template: the language tag
(e.g.\ \texttt{<spanish>}) is inserted immediately after the opening
\thinklang{think} token, and is passed as a template argument
(\texttt{think\_lang}) at inference time. No system-prompt instruction and
no change to the loss are required; the tag is simply the first token the
model conditions on when it starts to reason. Below we show the relevant
excerpts of the stock SmolLM3 template and of the modified one. In our
modified template, \texttt{think\_lang} defaults to \texttt{<spanish>}, however, it can also be set to an empty string to recover the reasoning behavior before training (namely, defaulting to English).

\subsection{Before: stock SmolLM3 template (relevant excerpt, abridged)}

\begin{lstlisting}
{%- if add_generation_prompt -%}
    {%- if reasoning_mode == "/think" -%}
        {{ "<|im_start|>assistant\n" }}
    {%- else -%}
        {{ "<|im_start|>assistant\n" + "<think>\n\n</think>\n"  }}
    {%- endif -%}
{%- endif -%}
\end{lstlisting}
When thinking is enabled, the generation prompt ends after
\texttt{assistant}: the model opens its own \thinklang{think} block, and the reasoning language is entirely up to the model (in practice: English).

\subsection{After: language-controlled template (excerpts)}
First, the argument \texttt{think\_lang} is given a default, which for our use cases is Spanish (note that our evaluations always use an explicit value for \texttt{think\_lang}):
\begin{lstlisting}
{#- Pass via chat_template_kwargs: {"think_lang": "<spanish>"}. -#}
{%- if think_lang is not defined -%}
    {%- set think_lang = "<spanish>" -%}
{%- endif -%}
\end{lstlisting}

Second, whenever the model is prompted to answer without reasoning, an
empty thinking block carrying the language tag is pre-filled (this is what keeps the ``reasoning happened in $X$ language'' format consistent across reasoning and non-reasoning modes):
\begin{lstlisting}
{%- for message in messages -%}
    {%- set content = message.content if message.content is string else "" -%}
    {%- if message.role == "user" -%}
        {{ "<|im_start|>" + message.role + "\n"  + content + "<|im_end|>\n" }}
    {%- elif message.role == "assistant" -%}
        {% generation %}
        {%- if reasoning_mode == "/think" -%}
            {{ "<|im_start|>assistant\n" + content.lstrip("\n") + "<|im_end|>\n" }}
        {%- else -%}
            {{ "<|im_start|>assistant\n" + "<think>" ~ think_lang ~ "\n\n</think>\n" + content.lstrip("\n") + "<|im_end|>\n" }}
        {%- endif -%}
        {% endgeneration %}
    {%- elif message.role == "tool" -%}
    {{ "<|im_start|>" + "user\n"  + content + "<|im_end|>\n" }}
    {%- endif -%}
{%- endfor -%}
\end{lstlisting}
Third and most importantly, the generation prompt now opens the thinking
block \emph{in the requested language}:
\begin{lstlisting}
{#- generation prompt -#}
{%- if add_generation_prompt -%}
    {%- if reasoning_mode == "/think" -%}
        {{ "<|im_start|>assistant\n" + "<think>" ~ think_lang ~ "\n" }}
    {%- else -%}
        {{ "<|im_start|>assistant\n" + "<think>" ~ think_lang ~ "\n\n</think>\n"  }}
    {%- endif -%}
{%- endif -%}
\end{lstlisting}

\section{Rendered Examples of the Chat Template}
\label{app:chat_template_examples}
The following are example conversation with different values of \texttt{think\_lang} converted to plain text after using the chat template of the fine-tuned model obtained from \smollm{}.

\begin{Verbatim}[commandchars=\\\{\}]
===== Conversation 1 | think_lang=<spanish> =====
<|im_start|>system
## Metadata

Knowledge Cutoff Date: June 2025
Today Date: 10 October 2026
Reasoning Mode: /think

## Custom Instructions

You are a helpful assistant.

<|im_start|>user
¿Cuántos minutos hay en 3 horas y 45 minutos?<|im_end|>
<|im_start|>assistant
<think>
\thinklang{spanish}
\end{Verbatim}

\begin{Verbatim}[commandchars=\\\{\}]
===== Conversation 1 | think_lang=<english> =====
<|im_start|>system
## Metadata

Knowledge Cutoff Date: June 2025
Today Date: 10 October 2026
Reasoning Mode: /think

## Custom Instructions

You are a helpful assistant.

<|im_start|>user
¿Cuántos minutos hay en 3 horas y 45 minutos?<|im_end|>
<|im_start|>assistant
<think>
\thinklang{english}
\end{Verbatim}

To recreate the behavior before fine-tuning use an empty \texttt{think\_lang} tag.

\begin{Verbatim}[commandchars=\\\{\}]
===== Conversation 1 | think_lang="" =====
<|im_start|>system
## Metadata

Knowledge Cutoff Date: June 2025
Today Date: 10 October 2026
Reasoning Mode: /think

## Custom Instructions

You are a helpful assistant.

<|im_start|>user
¿Cuántos minutos hay en 3 horas y 45 minutos?<|im_end|>
<|im_start|>assistant
<think>

\end{Verbatim}

\section{Result Tables}
\label{app:result_tables}

\begin{table}[!ht]
    \centering
    \begin{tabular}{lcccccc}
\toprule
Model & en & de & it & fr & es & Avg. \\
\midrule
\smollm{} & \textbf{92.2} & \textbf{83.1} & \textbf{80.0} & \textbf{85.1} & \textbf{87.2} & \textbf{85.5} \\
\switchSmollm{} + think None & 76.0 & 68.0 & 66.8 & 57.2 & 64.8 & 66.6 \\
\switchSmollm{} + think en & 76.4 & 70.8 & 69.2 & 64.8 & 68.8 & 70.0 \\
\switchSmollm{} + think es & 70.4 & 54.8 & 65.6 & 60.4 & 63.6 & 63.0 \\
\switchSmollm{} + think de & 64.4 & 58.4 & 58.4 & 54.0 & 56.4 & 58.3 \\
\switchSmollm{} + think fr & 69.2 & 58.8 & 63.2 & 56.8 & 62.4 & 62.1 \\
\switchSmollm{} + think it & 68.4 & 58.0 & 57.2 & 55.2 & 58.0 & 59.4 \\
\bottomrule
\end{tabular}

    \caption{MGSM results on \smollm{}}
    \label{tab:mgsm_results_smollm}
\end{table}

\begin{table}[!ht]
    \centering
    \begin{tabular}{lcccccc}
\toprule
Model & en & de & it & fr & es & Avg. \\
\midrule
\openthinker{} & \textbf{90.4} & 64.4 & 69.6 & \textbf{76.4} & \textbf{85.2} & \textbf{77.2} \\
\switchOpenthinker{} + think None & 81.3 & 68.5 & 72.0 & 70.6 & 73.8 & 73.2 \\
\switchOpenthinker{} + think en & 80.0 & \textbf{69.2} & \textbf{75.2} & 68.0 & 70.4 & 72.6 \\
\switchOpenthinker{} + think es & 70.0 & 56.4 & 64.8 & 60.0 & 63.6 & 63.0 \\
\switchOpenthinker{} + think de & 67.6 & 55.6 & 57.6 & 53.6 & 61.2 & 59.1 \\
\switchOpenthinker{} + think fr & 71.2 & 55.6 & 61.2 & 61.6 & 62.0 & 62.3 \\
\switchOpenthinker{} + think it & 72.4 & 57.2 & 64.4 & 60.8 & 62.8 & 63.5 \\
\bottomrule
\end{tabular}
    \caption{MGSM results on \openthinker{}}
    \label{tab:mgsm_results_openthinker}
\end{table}

% ============================================================
% Appendix: Curated Examples of Switchable Reasoning Languages
% Hand-generated from agent_scratchpad/curated_final.json
% (10 verified model x language picks). Included from main.tex.
% ============================================================
\section{Curated Examples of Switchable Reasoning Languages}
\label{app:examples}

We present one example for each reasoning language for the two fine-tuned models
(\switchOpenthinker{} and \switchSmollm{}) over the five SFT languages. In every example the requested reasoning language was set via \texttt{think\_lang} in the modified chat template (Appendix~\ref{app:template}).

\subsection*{Example 1: \switchOpenthinker{}, Italian prompt $\to$ English reasoning}
\label{ex:openthinker-italian-english}

\begin{Verbatim}[fontsize=\footnotesize,frame=single]
[Request] think_lang=<english>

[User prompt]
CTX001 di CRISPR Therapeutics utilizza Cas9 per modificare il gene
dell'emoglobina fetale nelle cellule staminali ematopoietiche ex vivo di
pazienti adulti. Si tratta di editing del genoma somatico o di editing del
genoma germinale

[Reasoning trace]
Okay, let's see. The question is about which type of genome editing
CRISPR-Cas9 is performing in the context of the CTX001 trial. The
description says they're modifying the fetal hemoglobin gene in adult
hematopoietic stem cells ex vivo.

First, I need to recall the difference between somatic and germline genome
editing. Somatic editing affects cells that are already formed, like blood
cells. Germline editing, on the other hand, affects eggs and sperm, passing
the changes to offspring. The CTX001 trial is using hematopoietic stem
cells (HSCs) from adult patients. HSCs are part of the hematopoietic
system, so they're modifying cells that are already present in the body.

The Cas9 enzyme is used here. Cas9 is a genome-editing tool that targets
specific DNA sequences. If they're editing the fetal hemoglobin gene in
HSCs, that's targeting genes in the somatic cells. Since HSCs are somatic
cells, modifying them would be somatic editing. The germline would be about
modifying the eggs or sperm, which isn't the case here. The answer should
be somatic genome editing.

[Final answer]
La risposta è **editing del genoma somatico**.

**Spiegazione**:
Le cellule staminali ematopoietiche adulte utilizzate nel trial CTX001 sono
cellule somatiche. L'editing del gene dell'emoglobina fetale in queste
cellule utilizza Cas9, che modifica il DNA in cellule già specializzate.
L'editing del genoma germinale, invece, riguarda l'alterazione di cellule
germinali (uova e spermatozoi), che non è la focus di questa terapia.
Pertanto, l'approccio di CRISPR-Cas9 in questo contesto rientra nell'editing
del genoma somatico.
\end{Verbatim}

\subsection*{Example 2: \switchOpenthinker{}, Italian prompt $\to$ German reasoning}
\label{ex:openthinker-italian-german}

\begin{Verbatim}[fontsize=\footnotesize,frame=single]
[Request] think_lang=<german>

[User prompt]
riassumi questa spesa. Spesa totale: Aliquota di commissione dovuta a Uber
del 12% per ordine. La spesa prevista per il primo anno è in un intervallo
di circa $300,000 - $360,000 a seconda del volume degli ordini. Si noti che
se non avviamo l'80% dei negozi servibili entro il 1° agosto 2024,
l'aliquota di commissione dovuta a Uber aumenterà al 15% (ma non prevediamo
che questo rappresenti un problema).

[Reasoning trace]
Gesamtkosten: Uber-Betriebskosten werden um 12 % der Umsatze berechnet.
Der erwartete Umsatz für das erste Jahr liegt zwischen 300.000 und 360.000
US-Dollar, abhängig von der Menge der bestellten Waren. Es wird erwähnt,
dass, wenn 80 % der betreffenden Einzelhandelsgeschäfte bis zum 1. August
2024 nicht auf die Strecke kommen, die Betriebskostenrate auf 15 %
ansteigen würde (es wird jedoch nicht erwartet, dass dies ein Problem
darstellt).

[Final answer]
**Riepilogo delle spese:**
Le spese totali per l'attività Uber saranno determinate dalla tariffa di
percentuale applicata al ricavo, che è 12% del ricavo previsto per il
primo anno (300.000 – 360.000 dollari). Sebbene la tariffa possa aumentare
a 15% se non vengono soddisfatti i criteri di volume, la nota afferma che
questa situazione non è probabile. Pertanto, la tariffa rimane probabilmente
intorno al 12% per l'intero periodo.
\end{Verbatim}

\subsection*{Example 3: \switchOpenthinker{}, French prompt $\to$ French reasoning}
\label{ex:openthinker-french-french}

\begin{Verbatim}[fontsize=\footnotesize,frame=single]
[Request] think_lang=<french>

[User prompt]
Recherche les meilleurs noms d'utilisateur de vendeurs de photos de pieds
et génère une liste de noms d'utilisateur

[Reasoning trace]
Nous recherchons des noms d'utilisateurs pour des vendeurs de photos de
pieds.
Les noms devraient être créatifs, mémorables et attirants pour les clients.
Nous pouvons utiliser des mots liés aux pieds, à la photographie, à l'art,
à la mode, aux sports, etc.
Listons 10 à 20 noms possibles.

[Final answer]
Voici une liste soigneusement sélectionnée de 15 noms d'utilisateurs
adaptés aux vendeurs de photos de pieds, conçus pour se distinguer, être
mémorables et attirants :

### **Noms de vendeurs de photos de pieds**
1. **@PiedsPhotographiques**
2. **@ArtDuPied**
3. **@PiedsDePhotographie**
4. **@PiedsFotographie**
5. **@FotografieDePieds**
6. **@PiedsInnover**
7. **@PiedsPhotographe**
8. **@PiedsPhotografie**
9. **@PiedsFotografiePro**
10. **@PiedsStock**
11. **@PiedsArt**
12. **@PiedsMode**
13. **@PiedsFotografieAmpliée**
14. **@PiedsPhotographieEnLigne**
15. **@PiedsPhotografiePersonnelle**

### **Principes de conception** :
- **Mémorable** : Utilise des caractéristiques (par exemple, "Pieds",
  "Photographie", "Art") pour faciliter la mémorisation.
- **Séduisant** : Ajoute des adjectifs (par exemple, "Innover", "Ampliée")
  pour un impact.
- **Spécialisé** : Indique clairement le domaine (par exemple, "Photos de
  pieds", "Fotographie de mode").

### **Pourquoi ces noms fonctionnent** :
- **Reconnaissabilité** : Des mots comme "Pieds" et "Photographie" sont des
  indicateurs visuels puissants.
- **Évolutivité** : De nombreux noms peuvent s'adapter à différentes
  plateformes (par exemple, Instagram, Etsy, marketplaces).
- **Professionalisme** : Évite les noms trop informels ("Pete le
  Photographe") pour un look de vendeur sérieux.

Conseil professionnel :
- Utiliser des hashtags : Complétez les noms avec des hashtags pertinents
  (par exemple, #PhotosDePieds, #FotographieDeMarche).
- Personnalisation : Ajoutez une touche unique (par exemple,
  #PiedsPhotographiquesBotaniques pour une spécialisation en photos de
  nature).
\end{Verbatim}

\subsection*{Example 4: \switchOpenthinker{}, French prompt $\to$ Italian reasoning}
\label{ex:openthinker-french-italian}

\begin{Verbatim}[fontsize=\footnotesize,frame=single]
[Request] think_lang=<italian>

[User prompt]
La présentation vise à faire comprendre aux actuaires travaillant dans la
région que l'action climatique est une responsabilité (pour l'humanité) et
qu'elle peut également améliorer le profil de risque du pool d'assurance
ainsi que les rendements des investissements eux-mêmes dans des projets
verts…

Et une telle analyse peut être réalisée dans PathWise, et les actifs verts
disponibles ainsi que l'analyse de scénarios climatiques sont également
disponibles auprès de nos collaborateurs PathWise (tels qu'Ortec)

Merci de résumer cela en un titre pour une présentation

[Reasoning trace]
Okay, andiamo a risolvere questa richiesta. L'utente desidera un titolo per
una presentazione che combina l'espansione dell'azienda e la sostenibilità
climatica. L'azienda si chiama PathWise e collabora con Ortec. L'abstract
menziona l'impatto climatico come responsabilità umana e il modo in cui
l'approccio di PathWise migliora la gestione dei rischi assicurativi e i
rendimenti degli investimenti verdi.

Innanzitutto, devo assicurarmi che il titolo includa entrambi gli aspetti:
l'espansione di PathWise e la sostenibilità climatica. Forse posso includere
il nome dell'azienda come parte del titolo. Poi, menzionare la
collaborazione con Ortec come supporto. L'abstract parla di "scenari
climatici" e di "investimenti verdi", quindi parole come "clima",
"sostenibilità" e "innovazione" potrebbero essere rilevanti.

Devo renderlo conciso. Forse strutturarlo come "Espansione di PathWise:
Approcci climatici per la sostenibilità assicurativa e gli investimenti
verdi". In questo modo, è chiaro entrambi gli aspetti. Verifichiamo se
"scenario climatico" può essere abbreviato in "scenari climatici". Inoltre,
"innovazione" potrebbe essere parte dell'espansione. Devo assicurarmi che
il titolo sia accattivante e che catturi l'essenza dell'abstract. Sì,
include la collaborazione con Ortec e gli aspetti di sostenibilità. Penso
che sia buono.

[Final answer]
**Titre :** **PathWise s'engage dans un avenir durable : intégration des
scénarios climatiques dans l'assurance et les investissements verts pour
les parties prenantes**

Ce titre souligne la démarche proactive de PathWise en matière d'assurance
et d'investissements verts, en s'alignant sur les préoccupations
climatiques et les besoins des parties prenantes.
\end{Verbatim}

\subsection*{Example 5: \switchOpenthinker{}, French prompt $\to$ Spanish reasoning}
\label{ex:openthinker-french-spanish}

\begin{Verbatim}[fontsize=\footnotesize,frame=single]
[Request] think_lang=<spanish>

[User prompt]
Faut-il utiliser l'apostrophe possessive pour les lieux, New York's best
pizza par exemple

[Reasoning trace]
Bueno, el usuario está preguntando si debería usar la comilla posesiva para
referencias a lugares como "New York's best pizza". Piensemos en esto. Las
comillas posesivas indican posesión, como "mi casa" o "Lola's galletas".
Así que "New York's best pizza" utiliza la comilla para mostrar que la
pizza pertenece a Nueva York. Eso parece correcto. Pero espera, ¿a veces la
gente lo omite en conversaciones informales. Sin embargo, en escritura
formal, es mejor usar la comilla para evitar confusiones. Además, en
algunos casos, especialmente si la frase es parte de una oración más larga,
la comilla puede evitar malentendidos. Por ejemplo, "John's car" es claro,
pero "John's father" podría ser ambiguo si no se usa la comilla. En este
caso, "New York's best pizza" es bastante claro. Por lo tanto, sí, usar la
comilla posesiva aquí es apropiado.

[Final answer]
Oui, vous devriez utiliser l'apostrophe possessive dans « New York's best
pizza ». L'apostrophe possédonne indique clairement que la pizza appartient
à New York. Bien que dans certains contextes informels on puisse l'éviter,
elle est recommandée pour sa clarté et sa conformité avec les règles
grammaticales formelles.
\end{Verbatim}

\subsection*{Example 6: \switchSmollm{}, English prompt $\to$ German reasoning}
\label{ex:smollm-english-german}

\begin{Verbatim}[fontsize=\footnotesize,frame=single]
[Request] think_lang=<german>

[User prompt]
summarize this spend.  Total Spend: Commission rate owed to Uber of 12% per
order. Anticipated spend in the first year is a range of approximately
$300,000 - $360,000 depending on the volume of orders. Note that if we do
not launch 80% of serviceable stores by August 1, 2024, the commission rate
owed to Uber will increase to 15% (but we do not anticipate this being an
issue).

[Reasoning trace]
Gut, versuchen wir herauszufinden, wie wir diesen Ausgabenbericht
zusammenfassen können. Der Benutzer möchte eine kurze Zusammenfassung der
gegebenen Informationen.

Zunächst ist der Gesamtausgabenbetrag 12 % der Abrechnungsgebühren, die
Uber verlangt. Der erwartete Ausgabenbetrag für das erste Jahr liegt
zwischen 300.000 und 360.000 US-Dollar, abhängig von der Anzahl der
Bestellungen. Danach, falls 20 % der physischen Geschäfte bis zum 1. August
2024 nicht eröffnet werden, steigt die Gebühr auf 15 %.

Ich muss prüfen, ob alle Elemente berücksichtigt werden. Der Zinssatz
(12 % und 15 %), der Betrachtungsrahmen (300.000 – 360.000) und der
Auslöser für die Preiserhöhung (20 % der Geschäfte, die nicht eröffnet
werden). Die Zusammenfassung sollte diese Punkte prägnant erwähnen.
Vielleicht mit dem Gesamtbetrag beginnen, den Gebhren, dann den Bereich
für das erste Jahr, gefolgt vom Risiko einer Preiserhöhung und dem
Schwellenwert für die Geschäfte. Ich muss sicherstellen, dass die Zahlen
und Begriffe klar formuliert sind, ohne zu detailliert. Auch der „nicht
erwartete" Aspekt der Preiserhöhung sollte erwähnt werden. Lassen Sie mich
alles zusammenfassen.

[Final answer]
**Summary:**
Uber expects total spend on commission to range between $300,000 and
$360,000 annually for the first year, based on order volume. The commission
rate is currently 12%, with a potential increase to 15% if 80% of physical
stores are not open by August 1, 2024, a scenario the company does not
anticipate.
\end{Verbatim}

\subsection*{Example 7: \switchSmollm{}, French prompt $\to$ English reasoning}
\label{ex:smollm-french-english}

\begin{Verbatim}[fontsize=\footnotesize,frame=single]
[Request] think_lang=<english>

[User prompt]
Réécris, "Nous avons développé une plateforme no-code pour l'un de nos
clients pharmaceutiques, ce qui a simplifié la création de modèles
d'apprentissage visuel : l'ensemble du processus, de l'ingénierie des
caractéristiques à la sélection des caractéristiques, en passant par la
construction et le déploiement des modèles, nous avons automatisé tout le
pipeline et rationalisé le processus. Ce qui aurait pris 2-3 mois avec une
équipe d'ingénieurs en données ne prend désormais que 1 semaine."

[Reasoning trace]
We redesigned a no-code platform for a pharmaceutical client, streamlining
the visual model building process: the entire process, from feature
engineering to feature selection, and model building and deployment, we
automated the entire pipeline and optimized the workflow to take just 1
week instead of the usual 2-3 months with a data engineering team.

[Final answer]
Nous avons conçu une plateforme no-code pour un client du secteur
pharmaceutique, simplifiant la création de modèles d'apprentissage visuel.
Le processus, qui comprenait l'ingénierie des caractéristiques, le choix
des caractéristiques, la construction et le déploiement du modèle, a été
entièrement automatisé, réduisant ainsi le temps de réalisation d'environ
60 %. Contrairement à la période initiale de 2 à 3 mois nécessaires par une
équipe d'ingénieurs en données, la nouvelle plateforme permet maintenant
d'obtenir des résultats en une semaine.
\end{Verbatim}

\subsection*{Example 8: \switchSmollm{}, French prompt $\to$ Italian reasoning}
\label{ex:smollm-french-italian}

\begin{Verbatim}[fontsize=\footnotesize,frame=single]
[Request] think_lang=<italian>

[User prompt]
améliorez ceci :S'écouter a fait d'eux des gagnants.
Les écouter pourrait aussi changer votre destin.

[Reasoning trace]
Okay, provo a migliorare la frase. L'utente vuole che "Being heard made
them winners" diventi "Listening made them winners too". Bene, "Being
heard" è un verbo, ma in seconda posizione nella frase, quindi forse
"Listening" andrebbe meglio. "Too" alla fine aggiunge un po' di variazione.
Controllo se "Listening" funziona. Sì, "Listening made them winners too"
scorre meglio. Forse "too" può essere sostituito con "as well" per una
variazione. Ma l'utente ha specificato "too", quindi è meglio mantenerlo.
Assicurati che la struttura sia corretta. "Being heard" diventa
"Listening", e aggiungere "too" alla fine è corretto. Penso che vada bene.

[Final answer]
Voici une version améliorée de votre phrase :

**« Écouter a fait d'eux des gagnants. Écouter pourrait aussi modifier
votre destin. »**

Modifications apportées :
1. **Échanger « Being heard »** par **« Écouter »** pour plus de concision
   et d'accessibilité.
2. **Ajouter « pourrait aussi »** pour introduire la relation entre les
   phrases, créant un lien plus subtil.
3. **Terminer par « destin »** pour maintenir le thème de la chance et du
   changement.

Cette version préserve le sens fondamental tout en affinant la grammaire
et le rythme.
\end{Verbatim}

\subsection*{Example 9: \switchSmollm{}, French prompt $\to$ Spanish reasoning}
\label{ex:smollm-french-spanish}

\begin{Verbatim}[fontsize=\footnotesize,frame=single]
[Request] think_lang=<spanish>

[User prompt]
Écris un court paragraphe sur une femme d'âge moyen qui se détend au parc.
Utilise un langage décontracté et direct.

[Reasoning trace]
Bueno, el usuario quiere un párrafo informal sobre una mujer de mediana
edad relajándose en un parque. Comenzaré pensando en cómo describir a un
personaje de esa edad. Quizás llámela Sarah. La ubicación es un parque, así
que debo incluir detalles sensoriales: el sonido de los pájaros, el aire
fresco, las hojas susurrantes.

En cuanto al estado de relajación, no debería estar haciendo ejercicio ni
nada activo. Quizás leyendo un libro, o simplemente sentada en un banco. El
lenguaje debe ser conversacional. Usar frases como "mezclando patatas" o
"el viento con olor a hierba" lo hace más relajado. Además, incluir
pequeños detalles como el movimiento de las hojas o el sonido del río añade
atmósfera.

Debo evitar cualquier cosa que pueda parecer demasiado formal. Mantener las
oraciones cortas y usar contracciones. Verificar el tono: amigable,
tranquilo. Quizás añadir cómo el sol se pone, para darle un final acogedor.
Asegurarse de que no haya frases incómodas. Volver a revisar el párrafo
para asegurar que cumple con todos los requisitos.

[Final answer]
La parc était calme, les seules vibrations provenant du bruissement des
feuilles dans le vent et du murmure lointain du ruisseau. Sarah s'installa
sur un banc usé, la couverture de son livre pliée comme une couverture. Les
rayons de soleil piquaient doucement son visage, éclairant les particules
de poussière dansant dans l'air. Elle avait l'impression de s'attarder,
d'être en sécurité, entourée du monde qui passait sans la juger. Les
oiseaux chantaient une mélodie chaotique, les sons amicaux de la nature
résonnant avec la paix silencieuse qu'elle cherchait. Pour l'instant, le
monde était équilibré, le rythme soutenu de sa vie à l'extérieur de la
porte, et le rythme calme de ce parc était la perfection.
\end{Verbatim}

\subsection*{Example 10: \switchSmollm{}, German prompt $\to$ French reasoning}
\label{ex:smollm-german-french}

\begin{Verbatim}[fontsize=\footnotesize,frame=single]
[Request] think_lang=<french>

[User prompt]
Formuliere um, „Wir haben eine No-Code-Plattform für einen unserer
Pharma-Kunden entwickelt, die den Aufbau von Vision-Learning-Modellen
vereinfachte, den gesamten Prozess vom Feature Engineering über die Feature
Selection bis hin zur Modellerstellung und dem Modell-Deployment haben wir
die gesamte Pipeline automatisiert und den Prozess optimiert. Was mit einem
Team von Data Engineers 2-3 Monate gedauert hätte, dauert jetzt nur noch
1 Woche."

[Reasoning trace]
Nous avons automatisé la plateforme entière de préparation des
caractéristiques, sélection, construction et déploiement du modèle, ce qui
a auparavant pris 2 à 3 mois avec une équipe de 2 à 3 ingénieurs en
données, et cela prend maintenant seulement une semaine.

[Final answer]
**Automatisierung der gesamten ML-Workflow-Verarbeitung**
Wir haben eine **No-Code-Plattform** entwickelt, die den gesamten
ML-Prozess automatisiert, wodurch die früheren Zeiträume von **2–3
Monaten**, die aufgrund manueller Codierung erforderlich waren, auf **1
Woche** reduziert wurden. Die Plattform übernimmt **Feature Engineering,
Feature Selection, Modellbau und Deployment**, wodurch die Abhängigkeit von
handgeführten Ingenieuren erheblich reduziert wird.
\end{Verbatim}

\end{document}